\documentclass[11pt]{article}

\usepackage[preprint]{acl}

\usepackage{times}
\usepackage{latexsym}
\usepackage{array}
\usepackage{comment}

\usepackage[T1]{fontenc}

\usepackage[utf8]{inputenc}

\usepackage{microtype}

\usepackage{inconsolata}

\usepackage{graphicx}

\newcommand{\toolName}{\textsc{AnnotateLLM}\xspace}

\usepackage{adjustbox}
\usepackage{pifont}
\usepackage{wasysym}
\usepackage{xspace}
\usepackage{multirow}
\usepackage{makecell}
\usepackage{float}
\newcommand{\cmark}{\ding{51}}
\newcommand{\pmark}{\LEFTcircle}
\newcommand{\xmark}{\ding{55}}

\newcolumntype{C}[1]{>{\centering\arraybackslash}m{#1}}

\title{\toolName: A Web Application Tool for LLM-based Text Annotation}

\author{Maxim Filimonov, Yuefeng Shi, Jose Camacho-Collados \\
    School of Computational and Mathematical Sciences, Cardiff University \\
    \texttt{FilimonovM@cardiff.ac.uk}
}

\begin{document}
\maketitle
\begin{abstract}

We present \toolName, an interactive web application developed to support domain experts in various fields to use LLMs for text annotation purposes. The system combines a user-friendly interface with many LLM-specific settings that users can adjust to optimise their particular tasks based on accuracy, cost, and time necessary to perform annotations. Crucially, the tool enables users to understand the implications of different LLM choices and variations in their annotations. In this paper, we describe the system architecture, design, and demonstrate its effectiveness on real-world examples through annotating different datasets, while showing how \toolName can accelerate the annotation process and lower the barrier for non-experts to conduct their research.

\end{abstract}

\section{Introduction}

Text annotation is one of the most foundational tasks in Natural Language Processing (NLP), helping to turn raw unstructured text data into machine-readable ground truth~\cite{marcus-etal-1993-building}. Even if its role has shifted from simple dataset labelling to higher-level work in evaluation, alignment, and model distillation, it remains increasingly important in a variety of areas~\cite{zhuang-2026-bnlp}. However, traditional manual annotation is costly, slow, and difficult to scale~\cite{snow-etal-2008-cheap}. 

Earlier efforts explored automated approaches such as weak supervision~\cite{ratner2017snorkel} and active learning~\cite{shen-etal-2017-deep}, though these methods still relied on task-specific model training. More recently, the emergence of Large Language Models (LLMs)~\cite{openai2026gpt6luna,grattafiori2024llama3herdmodels} have presented an opportunity to further automate the annotation workflow, and these models have been successfully applied to text annotation with varying success rates~\cite{gilardi2023chatgpt}. LLMs rely on flexible schemas, structured tags, and few-shot examples to produce accurate results, significantly reducing annotation time and cost~\cite{lin2024batchprompt, tan-etal-2024-large}. The potential of LLMs extends beyond NLP to many research areas, such as social science~\cite{ziems-etal-2024-large}, healthcare~\cite{shimizu-etal-2025-exploring}, and digital humanities~\cite{zhao-etal-2026-llms}, especially as the amount of unstructured data increases. Yet, there are still issues in LLM text annotation and it remains challenging for non-technical experts.

From an experimental design perspective, identical tasks can produce different results when nothing is changed in the prompts or logged hyperparameters due to proprietary LLM model changes~\cite{chen-2025-challenges-llm-application}. Moreover, LLMs are sensitive to minor variations in models, prompts, and hyperparameters, which can lead to inconsistent predictions or false negatives~\cite{baumann2025largelanguagemodelhacking}. Scaling to large document collections adds a further trade-off: single-instance processing is costly, whereas feeding too many documents at once can degrade quality and consistency, making early selection of an appropriate batch size critical~\cite{chen-etal-2026-understanding-llm,bertsch2026oolong,shi-etal-2026-text}. Consequently, transparently testing annotation configurations across scenarios is a crucial first step.

\begin{table*}[ht]
    \centering
    \begin{adjustbox}{width=0.98\textwidth}
    \begin{tabular}{C{11em} C{9em} C{7em} C{6em} C{6em} C{6em} C{7em}}
    \hline
        \textbf{Tool} & \textbf{Cost Model} & \textbf{No Coding} & \textbf{\makecell{Zero-Install\\LLM Web UI}} & \textbf{\makecell{Bulk\\Annotation}} & \textbf{\makecell{Batch Size \&\\Temperature}} & \textbf{\makecell{Model Select \&\\Compare}} \\
    \hline
        \toolName & Free (BYOK/Local) & \cmark & \cmark & \cmark & \cmark & \cmark \\
    \hline
        \multicolumn{7}{l}{\textbf{Open-Source Annotation Platforms}}\\
    \hline
        Potato & Free (BYOK/Local)  & \pmark \ CLI/YAML & \pmark \ Self-hosted & \cmark & \pmark \ YAML & \pmark\ YAML \\
        doccano & Free (No LLM) & \pmark \ CLI Setup & \xmark & \pmark \ Manual & \xmark & \xmark \\
        Label Studio & Free (BYOK) & \pmark \ XML/SDK  & \pmark \ Cloud & \cmark & \pmark \ SDK & \pmark \ Paid \\
    \hline
        \multicolumn{7}{l}{\textbf{Spreadsheet AI Add-Ins}}\\
    \hline
        GPT For Sheets / Autosheet & Paid \& BYOK & \cmark & \pmark \ Add-in & \cmark& \xmark & \pmark \ Select only \\
        Numerous.ai & Paid (Credits) & \cmark & \pmark \ Add-in & \cmark & \xmark & \xmark \\
    \hline
        \multicolumn{7}{l}{\textbf{Commercial Annotation Platforms}}\\
    \hline
        UBIAI & Paid \& BYOK & \cmark & \cmark & \cmark & \xmark & \pmark \ Select only \\
        Generative AI Lab & Paid \& BYOK & \pmark \ Server & \pmark \ Server & \cmark & \pmark \ Server & \pmark \ Models Hub \\
        Kili Technology & Paid \& BYOK & \pmark \ SDK & \cmark & \cmark & \pmark \ SDK & \pmark \ SDK \\
    \hline
        \multicolumn{7}{l}{\textbf{Qualitative Data Analysis Suites}}\\
    \hline
        ATLAS.ti & Paid (Bundled) & \cmark & \pmark \ Web QDA & \pmark \ QDA Scale & \xmark & \xmark \\
        MAXDQA & Paid (Add-on) & \cmark & \xmark & \pmark \ QDA Scale & \xmark & \pmark \ Select only \\
        NVivo & Paid (Add-on) & \cmark & \pmark \ Web QDA & \pmark \ QDA Scale & \xmark & \xmark \\
    \end{tabular}
    \end{adjustbox}
    \caption{Annotation tool comparison according to a set of selected features. Acronyms: \textit{BYOK} - Bring Your Own Key, \textit{CLI} - Command-line Interface, \textit{YAML} - Yet Another Markup Language, \textit{XML} - Extensible Markup Language, \textit{SDK} - Software Development Kit, \textit{QDA} - Qualitative Data Analysis}
    \label{tab:related-work}
\end{table*}

To address these gaps and to allow domain experts to closely work with LLMs for text annotation purposes, we introduce \toolName, a user-friendly web application designed specifically for LLM-assisted text annotation of large numbers of text documents. Our tool is designed so as to be used by non-LLM experts in order to better understand the design choices that are involved when using LLMs for text annotation. It facilitates their usage by providing a zero install, browser workspace that requires no coding skills. Beyond lowering the technical barrier, it equips domain specialists to perform text classification of large number of texts with direct visual control over multiple parameters, such as batch size, multi-model selection and side-by-side comparison. By abstracting away backend communication, structured output parsing, and evaluation workflows behind an intuitive interface, \toolName allows non-experts to leverage LLMs for text classification more transparently, reproducibly, and reliably without requiring specific knowledge in the field.

\section{Related Work}

There is an increase in the usage of LLMs as general-purpose annotation tools for NLP tasks~\cite{walshe-2025-automaticlabellingopensourcellms, klie-etal-2018-inception}. In addition, annotation tools have been developed to ease the task of text annotation, both manual and automatic, which can be split into several categories:

\noindent \textbf{Open-Source Annotation Platforms.} These are open-source self-hosted tools such as Potato~\cite{jurgens-etal-2026-potato}, doccano~\cite{doccano} or Label Studio~\cite{label-studio} that can be used for manual and AI-assisted annotations. However, manual text annotation is time-consuming, whereas deploying and wiring up LLMs can be a challenging and costly task for non-experts.

\noindent \textbf{Spreadsheet add-ins.} This includes tools that can be used directly in spreadsheets, such as ChatGPT for Excel and Google Sheets~\cite{openai_chatgpt_excel_sheets}, Autosheet~\cite{autosheet} and Numerous.ai~\cite{numerois-ai}. However, they do not provide dedicated UI or model evaluation.

\noindent \textbf{Commercial Annotation Platforms.} These are dedicated platforms that do not require expert coding skills, such as UBIAI~\cite{ubiai}, Generative AI Lab~\cite{generative-ai-lab} or Kili Technology~\cite{kili-technology}. Even though these tools provide extensive LLM-based text classification capabilities, they are less flexible than custom pipelines, and require a subscription, while the associated costs can scale quickly.

\noindent \textbf{Qualitative Data Analysis Suites.} This category includes qualitative analysis suites with built-in LLM features, such as ATLAS.ti~\cite{atlas-ti}, MAXQDA~\cite{maxdqa} and NVivo~\cite{NVivo}. These are complex and expensive pieces of software optimised for interpretive qualitative coding rather than structured classification of large numbers of texts.

A comparison summary of these tools and \toolName is provided in Table~\ref{tab:related-work}. In general, most of these tools involve substantial upfront cost or require expert knowledge to deploy and to effectively use the systems. Moreover, they do not offer the functionalities of \toolName in terms of setup customisation and result visualisation.

\section{\toolName: An LLM-based Text Annotation Tool}

\toolName is an interactive system that enables users to automatically classify, validate, and visualise text annotation results. It is designed to support researchers conducting diverse classification tasks by automating time-consuming annotation processes, while ensuring that generated results fully conform with the user’s requirements.

\begin{figure*}[h]
    \centering
    \includegraphics[width=0.95\textwidth]{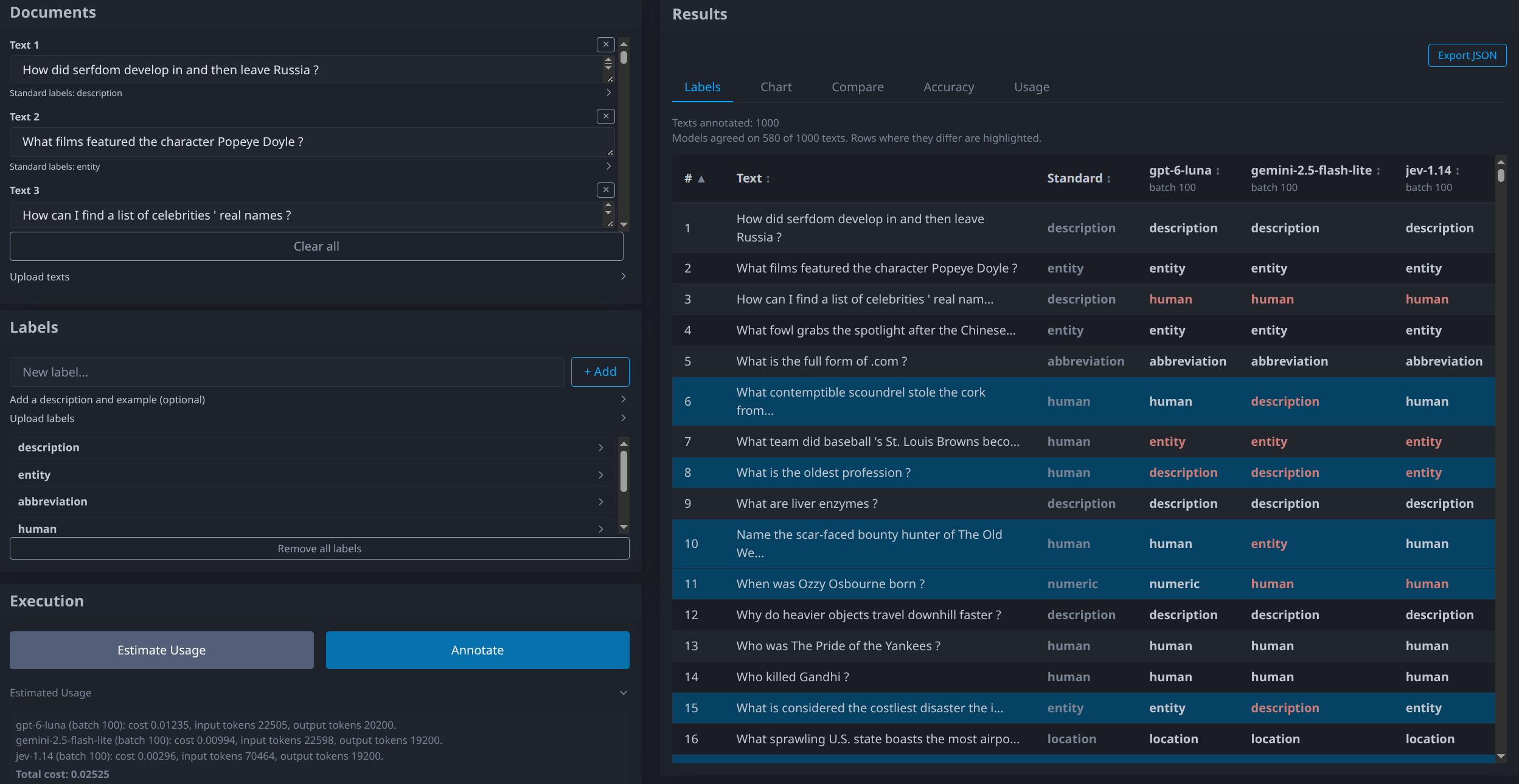}
    \caption{\toolName web interface including the results of three models with respect to gold standard labels.}
    \label{fig:app-interface}
\end{figure*}

\subsection{System overview}

\toolName is a full-stack web application designed in Python, and it is available as a demo here: https://annotatellm.cardiffnlp.co.uk. It is packaged as a Docker container and deployed using Fly.io~\cite{flyio} platform. Figure~\ref{fig:app-interface} shows \toolName web app interface. Frontend is written using FastHTML~\cite{fasthtml}. The backend components include a REST API layer responsible for the text classification by orchestrating API calls to OpenRouter~\cite{openrouter}. 

Considering OpenRouter includes hundreds of models, \toolName is designed to be fully model-agnostic. Furthermore, general decision models, such as TypeSafe AI Jev~\cite{typesafe2026jev114}, have recently emerged as an effective lower-cost alternative to traditional LLMs designed specifically for bounded structured choices, scores and probabilities instead of text~\cite{duan2026generaldecisionmodelsbenchmarking}. Those models are also used in \toolName. Finally, being model-agnostic allows embedding any self-developed annotation language models in the platform, e.g., fine-tuned encoder-based language models \cite{liu2019robertarobustlyoptimizedbert}.

\subsection{Workflow}

The user workflow involves the following steps, which are implemented as separate modules in the user interface, and are described in further detail in the following subsections:
    
\noindent \textbf{1.} Input or upload texts (e.g., movie reviews) to classify with optional gold standard labels.

\noindent \textbf{2.} Define the classification labels with optional descriptions and examples. In the case of movie reviews, this can be \textit{positive}, \textit{negative} and \textit{neutral}.

\noindent \textbf{3.} Set up optional parameters to configure the system, test performance of various models, batch sizes, temperature, and their applicability for the current task.

\noindent \textbf{4.} Send the API calls and produce the results. Documents are sent in batches, while for each model 10 API calls are sent at the same time. 

\noindent \textbf{5.} Generate a classification report and optional comparison with the provided gold standard labels. Users can also export the results in JSON format for further processing in a tool of their choice.

\subsubsection{Document input and parsing}
\label{sec:document-parsing}

Users begin by providing texts (e.g., sentences or documents) for classification via three options: (1)~manual entry; (2)~TXT file with one independent text per line; (3)~JSONL file with one JSON object per line containing the \textit{text} and optional gold standard \textit{labels}.

\subsubsection{Label configuration}
\label{sec:label-configuration}

To define the classification task, users must provide the labels. This can be done manually, or users can upload a JSON file with the list of labels. Each label can have an optional description and example to aid the system with classification (one-shot).

\subsubsection{Optional settings}
\label{sec:optional-settings}

\toolName includes a number of additional optional settings\footnote{Screenshot of optional settings is shown in Appendix~\ref{sec:appendix-b-settings}} that can be tweaked by the user:

\noindent \textbf{LLM model selection.} Users are able to pick several models and compare results between those to select the most optimal model for each particular use case. \toolName currently has a number of models available to test, which includes commercial models, such as Google Gemini 2.5 Flash Lite~\cite{comanici2025gemini25pushingfrontier}, OpenAI GPT-6 Luna~\cite{openai2026gpt6luna}, Anthropic Claude Haiku 5.5~\cite{anthropic2026haiku55systemcard}, open-weight models, such as Meta Llama 3.3 70B Instruct~\cite{grattafiori2024llama3herdmodels}, Qwen 3.7 27B~\cite{yang2025qwen3technicalreport}, DeepSeek-V4.1-Flash~\cite{deepseekai2026deepseekv41flashpushinglimitskv}, and OpenAI GPT-OSS-20B~\cite{openaigptoss20b}, and decision models, such as TypeSafe AI Jev 1.14~\cite{typesafe2026jev114}.

\noindent \textbf{Batch size adjustments.} Users can change the batch size for all models at the same time, or they can adjust the batch size per model to compare results of the same model with different batch sizes.

\noindent \textbf{Temperature adjustment.} By default, OpenRouter API calls omit temperature upstream, so the provider applies its own default value. Users can set their own value from 0.0 to 2.0 with lower values for more consistent and predictable results and higher values for more creative results.

\noindent \textbf{Test runs.} Users can specify the number of texts in the test run alongside the selection method (random, first \textit{N} texts, last \textit{N} texts).

\noindent \textbf{Multi-label classification.} By selecting this option, users can allow multiple labels per text.

\noindent \textbf{Custom API key.} \toolName uses a limited OpenRouter API key with strict limits on usage by default. Users can alternatively supply their own API key to remove those limits.

Providing texts, labels with description and examples, and advanced parameters is enough for \toolName to automatically deal with input and output structures, prompt generation, and API handling. This allows users to focus on their specific task without specialist coding or LLM knowledge, while still being able to adjust a number of LLM-specific options, such as the model selection, batch size, or temperature evaluation.

\subsubsection{Cost estimation}
\label{sec:cost-estimation}

Since \toolName relies on the external OpenRouter API, before each annotation, the tool automatically estimates the cost. To eliminate the possibility of extra high costs due to wrong setups, there is a limit for each annotation task. Cost is calculated in US Dollars.

\subsubsection{Annotation and results visualisation}
\label{sec:results-visualisation}

\begin{figure}[h]
    \centering
    \includegraphics[width=\columnwidth]{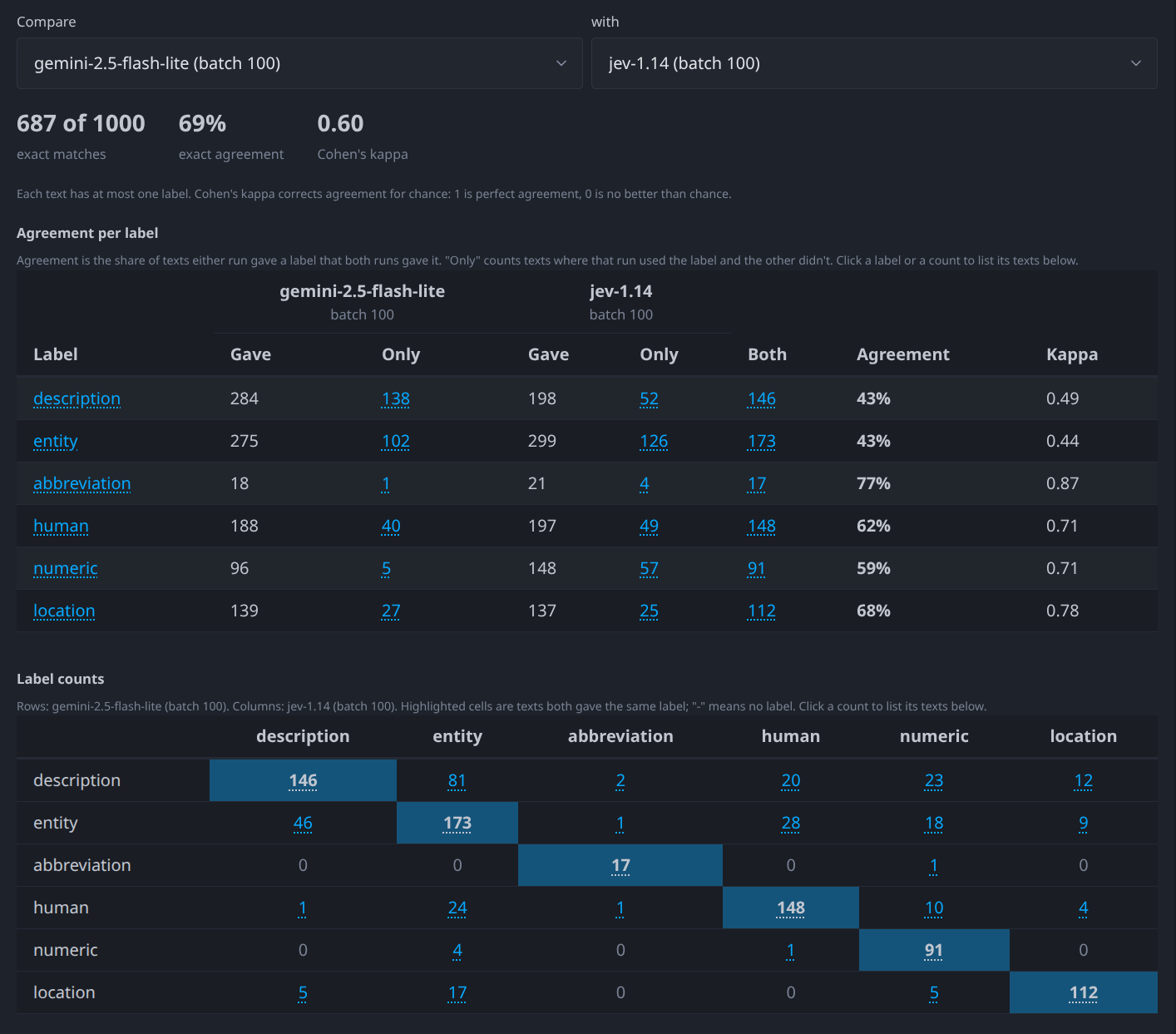}
    \caption{Example comparison between two models results showing statistics, agreements per label and confusion matrix.}
    \label{fig:example-comparison}
\end{figure}

Based on the task configuration, \toolName produces a list of labels for each document. The documents are sent in batches of the chosen size. To speed up the process, for each model, 10 API calls are sent simultaneously. Example results are presented in Figure~\ref{fig:app-interface}. The figure shows that if multiple models are selected, users can see the results for each of these models, and an option to compare those results, including overall statistics, comparisons per-label, and an interactive confusion matrix, where users can inspect mismatches and annotation errors. Additionally, Cohen's Kappa is calculated to measure the agreement between models while adjusting for the agreement expected by random chance~\cite{han2025judgesverdictcomprehensiveanalysis}. Figure~\ref{fig:example-comparison} shows a screenshot with an example comparison results between two models.

\noindent \textbf{Evaluation.} If gold standard labels are provided during the configuration, users get the accuracy statistics for each selected model. This includes precision, recall, F1 micro-average, F1 macro-average and per-label F1 scores. In addition, the usage tab shows the statistics with the costs and the times involved. See Appendix~\ref{sec:appendix-b-results} for more screenshots of the interactive result visualisation page.

\section{Case Studies}

This section outlines some of the studies that can be carried out directly using our LLM-based annotation tool. For brevity, in this section we aggregate the interactive visual dashboard outputs from \toolName as described in Section~\ref{sec:results-visualisation} in tables, with screenshots available in Appendix~\ref{sec:appendix-b-results}.

\noindent \textbf{Datasets.} To show the applicability of \toolName in different areas and tasks, we used a diverse set of datasets (see Table~\ref{tab:datasets}). For all datasets, 1000 text documents were selected at random.

\begin{table}[t]
    \centering
    \setlength{\tabcolsep}{4pt}
    \begin{adjustbox}{width=0.98\columnwidth}
    \begin{tabular}{@{}c C{5.5em} c c@{}}
        \textbf{Dataset} & \textbf{Task} &  \textbf{Labels} &  \textbf{Multi} \\
        \hline
        \makecell{Amazon Counterfactual \\ \cite{oneill-etal-2021-wish}} & Counterfactual detection & 2 & \xmark \\
        \hline
        \makecell{MentalManip \\ \cite{wang-etal-2024-mentalmanip}} & People dialogues & 2 & \xmark \\
        \hline
        \makecell{BBC News \\ \small\cite{greene2006practical}} & News categorisation & 5& \xmark \\
        \hline
        \makecell{TREC-QC \\ \cite{li-roth-2002-learning}} & Question types & 6 & \xmark \\
        \hline
        \makecell{SemEval \\ \cite{mohammad-etal-2018-semeval}} & Emotion detection & 4 & \xmark \\
        \hline
        \makecell{TweetTopic \\ \cite{antypas-etal-2022-twitter}} & Topic classification & 19 & \cmark \\
    \end{tabular}
    \end{adjustbox}
    \caption{Selected text classification datasets. \textit{Multi} column shows whether the dataset can contain more than one label per text (i.e., multi-label).}
    \label{tab:datasets}
\end{table}

\subsection{Model evaluation}
\label{sec:model-evaluation}

For this case study, \toolName is used to compare the performance of various models in existing text classification datasets. This provides a straightforward view of the performance and efficiency using different LLMs, and enables direct side-by-side comparison for users for their specific task. The following models are considered: GPT-6 Luna, Claude Haiku 5.5, Llama 3.3 70B Instruct and Jev 1.14. The batch size is 100 texts, and the temperature is set to default by the models.

\noindent \textbf{Results.} The results are shown in Table~\ref{tab:case-1}. The most accurate results across all the datasets are produced by commercial LLMs - GPT-6 Luna and Claude Haiku 5.5. The least accurate results in most cases are observed with Llama 3.3 70B Instruct with accuracy dropping to as low as 63\% on BBC News dataset while other models maintain consistent above 95\% accuracy for this test.

On the other hand, TypeSafe Jev 1.14 shows high accuracy and Cohen's Kappa values across all the datasets, while costing up to 10 times less and producing results at least 10 times faster. This makes Jev a cost-effective choice for these types of dataset, although it struggles in multi-label classification.

\begin{table}[t]
    \centering
    \begin{adjustbox}{width=0.98\columnwidth}
    \begin{tabular}{@{}c c c c c c c @{}} 
    \hline
         \textbf{Dataset} & \textbf{Model} & \textbf{Acc} & \textbf{F1} &\textbf{Kappa} & \textbf{Cost} & \textbf{Time} \\
    \hline
    \multirow{4}{*}{\makecell{Amazon \\ Counter-\\factual}}
        & GPT & 90 & 90 & 0.80 & 0.020 & 24.6 \\
        & Claude & \textbf{92} & \textbf{92} & \textbf{0.84} & 0.030 & 19.0 \\
        & Llama & 75 & 73 & 0.5 & 0.036 & 20.7 \\
        & Jev & 80 & 80 & 0.61 & \textbf{0.004} & \textbf{2.4} \\
    \hline
    \multirow{4}{*}{\makecell{Mental\\Manip}}
        & GPT & \textbf{68} & \textbf{68} & \textbf{0.35} & 0.017 & 30.5 \\
        & Claude & 58 & 52 & 0.15 & 0.039 & 14.9 \\
        & Llama & 60 & 59 & 0.19 & 0.125 & 29.1 \\
        & Jev & 63 & 62 & 0.26 & \textbf{0.008} & \textbf{0.8} \\
    \hline
        \multirow{4}{*}{\makecell{BBC\\News}}
        & GPT & \textbf{96} & \textbf{96} & \textbf{0.95} & 0.013 & 10.6 \\
        & Claude & \textbf{96} & \textbf{96} & \textbf{0.95} & 0.081 & 12.4 \\
        & Llama & 63 & 62 & 0.53 & 0.083 & 138.0 \\
        & Jev & \textbf{96} & \textbf{96} & \textbf{0.95} & \textbf{0.025} & \textbf{1.3} \\
    \hline
        \multirow{4}{*}{\makecell{TREC-\\QC}}
        & GPT & 88 & 90 & 0.85 & 0.013 & 16.8 \\
        & Claude & \textbf{90} & \textbf{91} & \textbf{0.87} & 0.020 & 21.2 \\
        & Llama & 71 & 75 & 0.64 & 0.026 & 17.6 \\
        & Jev & 78 & 81 & 0.72 & \textbf{0.004} & \textbf{0.4} \\
    \hline
        \multirow{4}{*}{\makecell{Sem\\Eval}}
        & GPT & 77 & \textbf{74} & 0.67 & 0.014 & 13.0 \\
        & Claude & 78 & 73 & 0.68 & 0.016 & 12.4 \\
        & Llama & 76 & 73 & 0.66 & 0.037 & 29.5 \\
        & Jev & \textbf{79} & \textbf{74} & \textbf{0.69} & \textbf{0.004} & \textbf{0.6} \\
    \hline
        \multirow{4}{*}{\makecell{Tweet\\Topic\\(multi-\\label)}}
        & GPT & \textbf{48} & \textbf{58} & \textbf{0.56} & \textbf{0.018} & 15.9 \\
        & Claude & 47 & 56 & 0.53 & 0.025 & 22.0 \\
        & Llama & \textbf{48} & 53 & 0.51 & 0.055 & 34.6 \\
        & Jev & 36 & 42 & 0.4 & 0.025 & \textbf{1.2} \\
    \hline
    \end{tabular}
    \end{adjustbox}
    \caption{Model evaluation. \textit{Acc} and \textit{F1} represent accuracy and F1 score (\%), \textit{Cost} is measured in USD, \textit{Time} shows elapsed time in seconds for \toolName analysis. The best metrics for each dataset are bolded.}
    \label{tab:case-1}
\end{table}

\subsection{Batch size evaluation}
\label{sec:batch-evaluation}

In this example, \toolName is used to compare results of the same models with different batch sizes using GPT-OSS-20B and GPT-6 Luna, which performed well in the previous evaluation\footnote{Additional results for Llama are shown in Appendix~\ref{sec:appendix-a}.}.

\noindent \textbf{Results.} The results on the question classification dataset TREC-QC are shown in Table~\ref{tab:case-2}. As mentioned in Section~\ref{sec:results-visualisation}, 10 API calls are sent in parallel for each selected model and batch size pair, which significantly shortens the annotation time in \toolName up to 10 times. The results include an additional column with the required time as if there was no parallelisation. Results produced by all models show a consistent drop in accuracy at batch size 1. That occurs because models evaluate each question independently against abstract question categories without being able to see the actual dataset's surface patterns and categorical variety~\cite{pipal2026researcherswaste80llm}.

Despite the changes in the batch size, the results produced by GPT-6 Luna remain consistently accurate with the accuracy score above 80\% and Cohen's Kappa above 0.8. However, batch sizes also have an effect on the price and time. In contrast, results of the open-weight GPT-OSS model shows a significant accuracy drop with higher batch sizes, which reinforces the need for a careful analysis before deciding on the batch size.

\begin{table}[t]
    \centering
    \begin{adjustbox}{width=0.98\columnwidth}
    \begin{tabular}{@{} c c c c c c c @{}} 
    \hline
        \textbf{Model} & \textbf{\makecell{Batch\\Size}} & \textbf{Acc} & \textbf{F1} & \textbf{Cost} & \textbf{\makecell{Time\\(Ours)}} & \textbf{\makecell{Time\\(Seq)}} \\
    \hline
    \multirow{6}{*}{\makecell{\makecell{GPT-6\\Luna}}}
        & 1 & 63 & 70 & 0.072 & 315 & 1700 \\
        & 10 & 85 & 88 & 0.021 & 60 & 340 \\
        & 50 & \textbf{88} & \textbf{90} & 0.014 & 22 & 188 \\
        & 100 & \textbf{88} & \textbf{90} & 0.013 & \textbf{14} & 119 \\
        & 500 & 86 & 88 & \textbf{0.007} & 36 & 72 \\
        & 1000 & 86 & 89 & \textbf{0.007} & \textbf{47} & \textbf{47} \\
    \hline
    \multirow{6}{*}{\makecell{GPT-\\OSS-\\20B}}
        & 1 & 68 & 73 & 0.028 & 635 & 4000 \\
        & 10 & \textbf{77} & 80 & 0.009 & 168 & 750 \\
        & 50 & 75 & \textbf{80} & \textbf{0.005} & 99 & 242 \\
        & 100 & 66 & 74 & 0.004 & 60 & 167 \\
        & 500 & 37 & 39 & 0.001 & 60 & 120 \\
        & 1000 & 6 & 4 & 0.001 & \textbf{32} & \textbf{32} \\
    \end{tabular}
    \end{adjustbox}
    \caption{Results comparison for varying batch sizes on TREC-QC. \textit{Time(Ours)} and \textit{Time(Seq)} show elapsed time in seconds for \toolName analysis (including parallelisation) and sequentially, respectively. Best results for each batch are bolded.}
    \label{tab:case-2}
\end{table}

\subsection{Model comparison (same LLM family)}
\label{sec:family-comparison}

\toolName is used to compare results between models within the same family, i.e. different versions of Anthropic Claude. The comparison is important because newer models usually involve higher costs compared to older models, whereas using a cheaper model for the user's specific task might provide a similar or sufficient accuracy.

\noindent \textbf{Results.} The results on the SemEval emotion detection dataset are shown in Table~\ref{tab:case-3}. In addition to accuracy comparison with gold standard, side-by-side agreement comparison between all the models is shown\footnote{Additional results for Gemini are shown in Appendix~\ref{sec:appendix-a}.}. This allows users to select an appropriate cheaper and faster model based on test run for their specific task. The agreement remains consistent between models with the average value of $\sim$78\% and Kappa 0.68. Even though Claude Sonnet 5.5~\cite{anthropic2026sonnet55systemcard} is designed for deeper reasoning, it does not perform better than $\sim$15 cheaper Haiku 5.5 on this specific task. Older models such as Claude Haiku 4.5~\cite{anthropic2025haiku45systemcard} and Claude Sonnet 4.6~\cite{anthropic2025sonnet46systemcard} perform similarly to the newer models. However, there is an accuracy increase from Haiku 4.5 to 5.5 from 74\% to 80\%.

\begin{table}[t]
    \centering
    \begin{tabular}{@{} c c c c @{}}
    \hline
        \textbf{Model 1} & \textbf{Model 2} & \textbf{Agr} & \textbf{Kappa} \\
    \hline
        \multirow{4}{*}{\makecell{Haiku 4.5 \\ \footnotesize{cost: 0.109} \\ \footnotesize{\textbf{time: 5.6 s}}}}
        & Gold \footnotesize{\textit{(F1: 0.72)}} & 74 & 0.64 \\
        & Sonnet 4.6 & 83 & 0.75 \\
        & Haiku 5.5 & 80 & 0.71 \\
        & Sonnet 5.5 & 80 & 0.72 \\
    \hline
        \multirow{3}{*}{\makecell{Sonnet 4.6 \\ \footnotesize{cost: 0.296} \\ \footnotesize{time: 12.5 s}}}
        & Gold \footnotesize{\textit{(\textbf{F1: 0.75})}} & 79 & 0.70 \\
        & Haiku 5.5 & 85 & 0.78 \\
        & Sonnet 5.5 & 86 & 0.80 \\
    \hline
        \multirow{3}{*}{\makecell{Haiku 5.5 \\ \footnotesize{\textbf{cost: 0.018}} \\ \footnotesize{time: 16.7 s}}}
        & Gold \footnotesize{\textit{(\textbf{F1: 0.75})}} & \textbf{80} & \textbf{0.70} \\
        & Sonnet 5.5 & 86 & 0.80 \\
        & & & \\
    \hline
        \mbox{Sonnet 5.5} & Gold \footnotesize{\textit{(F1 0.73)}} & 78 & 0.68 \\
        \multicolumn{4}{l}{\footnotesize{cost: 0.274 \quad time: 12.0 s}} \\
    \end{tabular}
    \caption{Results comparison for different models within the Claude LLM family on SemEval dataset. \textit{Agr} column shows agreement percentage (i.e., share of texts both runs gave the same label) between the selected models. The best results with respect to the gold standard are bolded.}
    \label{tab:case-3}
\end{table}

\section{Conclusion}

Non-expert users tend to rely on LLMs for automatic text classification. However, this comes with unintended consequences, and its usage is far from straightforward. This paper introduces \toolName, a web application that is designed to automate text annotation processes and support non-expert users. The tool allows usage of state-of-the-art LLMs for annotation of large numbers of texts without having specific knowledge of LLMs or software engineering. Being able to perform test runs and having a large number of easily adjustable parameters provides users with capabilities to find the best suitable setup for their particular task. \toolName does not require expert coding or LLM skills, and it automatically deals with prompt generation, handles input and output structure, and abstracts away API handling from the users' hands. Moreover, users can easily visualise results from LLM annotation, perform a manual inspection or even compare across different models.

\noindent \textbf{Limitations and future work.} \toolName is limited by the number of documents that can be submitted at one time to 1,000. Being able to use more documents requires storing them server-side. We are considering this improvement and an API extension. Lastly, \toolName provides LLM results as-is without reasoning output from the models. Making reasoning available alongside the results would allow users making better informed decisions for their specific tasks.

\section*{Acknowledgments}

\paragraph{AI usage:} The frontend interface of \toolName was developed with the help of Anthropic Claude Opus 5.5.

\section*{Ethical Considerations}

Although \toolName stores all datasets, prompts and annotation exclusively in the user's browser with zero server-side persistence, it relies on external LLM API Calls for inference, so users must be aware that data classified in the app should be anonymized with all the personally identifiable or confidential information removed beforehand to ensure compliance with privacy regulations.

\toolName is using existing LLMs through OpenRouter API carrying over all the positive and negative aspects of the underlying models. However, it is implied that the tool remains model-agnostic, which allows embedding any self-developed annotation language models in the future. 

Finally, underlying LLM models can propagate and systematically amplify societal or demographic biases from their pretrained data. Consequently, the tool should be used as an annotation helper rather than an autonomous source of gold standard labels, with users auditing outputs for fairness, verifying critical classifications, and transparently disclosing AI usage in annotation in downstream reporting.


\bibliography{custom}

\newpage

\appendix

\section{\toolName Supplementary Results}
\label{sec:appendix-a}

Table~\ref{tab:appendix-batch-evaluation} shows comparison for varying batch sizes on TREC-QC dataset for Meta Llama 3.3 70B Instruct.

\begin{table}[h]
    \centering
    \begin{adjustbox}{width=0.98\columnwidth}
    \begin{tabular}{@{} c c c c c c c @{}} 
    \hline
        \textbf{Model} & \textbf{\makecell{Batch\\Size}} & \textbf{Acc} & \textbf{F1} & \textbf{Cost} & \textbf{\makecell{Time\\(Ours)}} & \textbf{\makecell{Time\\(Seq)}} \\
    \hline
    \multirow{6}{*}{\makecell{Llama\\3.3\\70B}}
        & 1 & 55 & 60 & 0.151 & 74 & 500 \\
        & 10 & 66 & 70 & 0.037 & 30 & 180 \\
        & 50 & 70 & 74 & 0.028 & 25 & 164 \\
        & 100 & \textbf{72} & \textbf{75} & \textbf{0.026} & \textbf{19} & \textbf{190} \\
        & 500 & \textbf{72} & 74 & 0.025 & 74 & 148 \\
        & 1000 & 65 & 68 & 0.024 & 147 & 147 \\
    \end{tabular}
    \end{adjustbox}
    \caption{Results comparison for varying batch sizes on TREC-QC for Meta Llama 3.3 70B Instruct.}
    \label{tab:appendix-batch-evaluation}
\end{table}

Table~\ref{tab:appendix-family-comparison} shows comparison between Google Gemini models on the SemEval emotion detection dataset.

\begin{table}[h]
    \centering
    \begin{tabular}{@{} c c c c @{}}
    \hline
        \textbf{Model 1} & \textbf{Model 2} & \textbf{Agr} & \textbf{Kappa} \\
    \hline
        \multirow{4}{*}{\makecell{2.5 Flash Lite \\ \footnotesize{\textbf{cost: 0.014}} \\ \footnotesize{\textbf{time: 5.1 s}}}}
        & Gold \footnotesize{\textit{(F1 73\%)}} & 78 & 0.68 \\
        & 3.1 Flash Lite & 85 & 0.79 \\
        & 3.8 Flash & 84 & 0.77 \\
        & 4 Hydrogen & 84 & 0.78 \\
    \hline
        \multirow{3}{*}{\makecell{3.1 Flash Lite \\ \footnotesize{cost: 0.039} \\ \footnotesize{time: 5.2 s}}}
        & Gold \footnotesize{\textit{(F1 74\%)}} & 77 & 0.68 \\
        & 3.8 Flash & 84 & 0.77 \\
        & 4 Hydrogen & 85 & 0.78 \\
    \hline
        \multirow{3}{*}{\makecell{3.8 Flash \\ \footnotesize{cost: 0.170} \\ \footnotesize{time: 44.9 s}}}
        & Gold \footnotesize{\textit{(F1 76\%)}} & \textbf{80} & \textbf{0.70} \\
        & 4 Hydrogen & 89 & 0.84 \\
        & & & \\
    \hline        
        \mbox{4 Hydrogen} & Gold \footnotesize{\textit{(F1 0.75)}} & 79 & 0.70 \\
        \multicolumn{4}{l}{\footnotesize{cost: 0.489 \quad time: 52.3 s}} \\
    \end{tabular}
    \caption{Results comparison for different models within the Google Gemini LLM family on SemEval dataset. \textit{Agr} column shows agreement percentage (i.e., share of texts both runs gave the same label) between the selected models. The best results with respect to the gold standard are bolded.}
    \label{tab:appendix-family-comparison}
\end{table}

\newpage

\section{\toolName screenshots}
\label{sec:appendix-b}

\subsection{Optional settings}
\label{sec:appendix-b-settings}

\begin{figure}[H]
    \centering
    \includegraphics[width=\columnwidth]{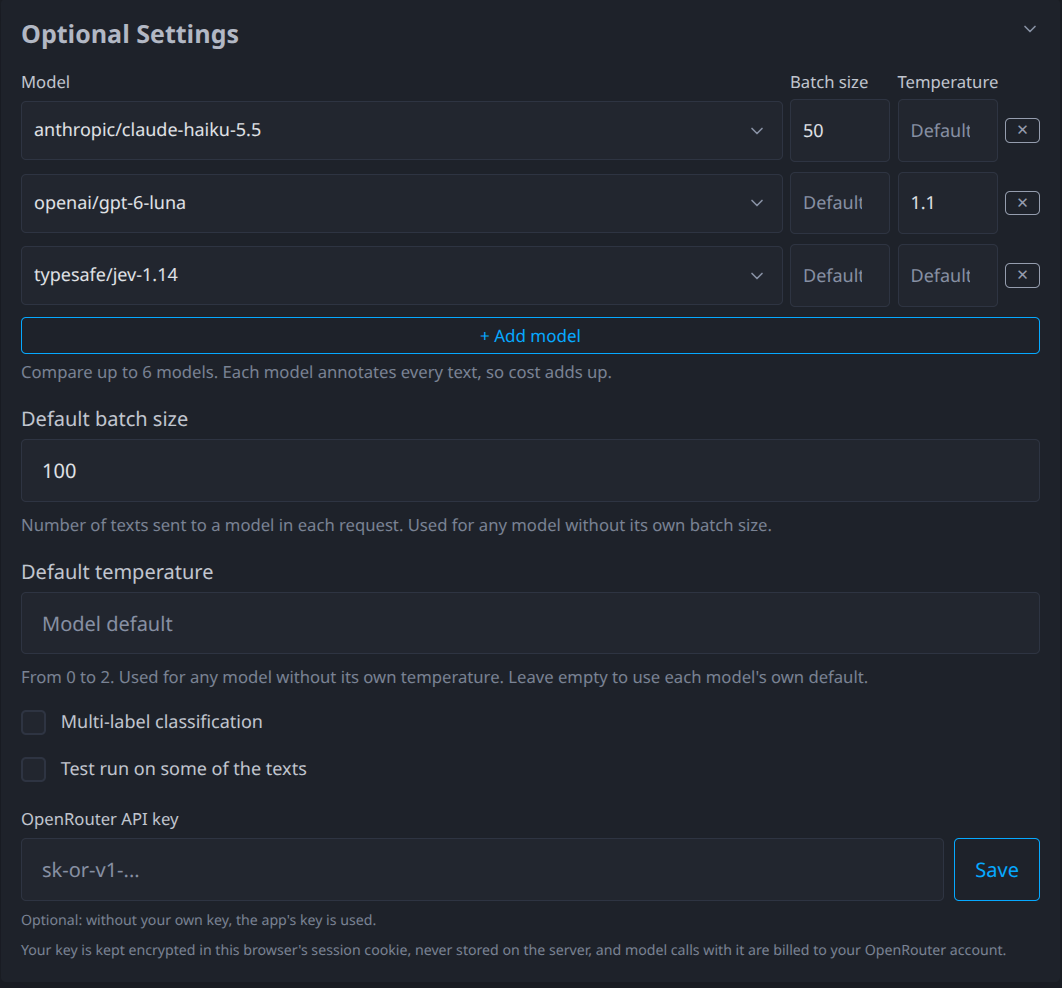}
    \caption{Available optional settings.}
    \label{fig:appendix-optional-settings}
\end{figure}

Figure~\ref{fig:appendix-optional-settings} shows the optional settings section of \toolName with the currently available parameters described in Section~\ref{sec:optional-settings}

\subsection{Results}
\label{sec:appendix-b-results}

\begin{figure}[H]
    \centering
    \includegraphics[width=\columnwidth]{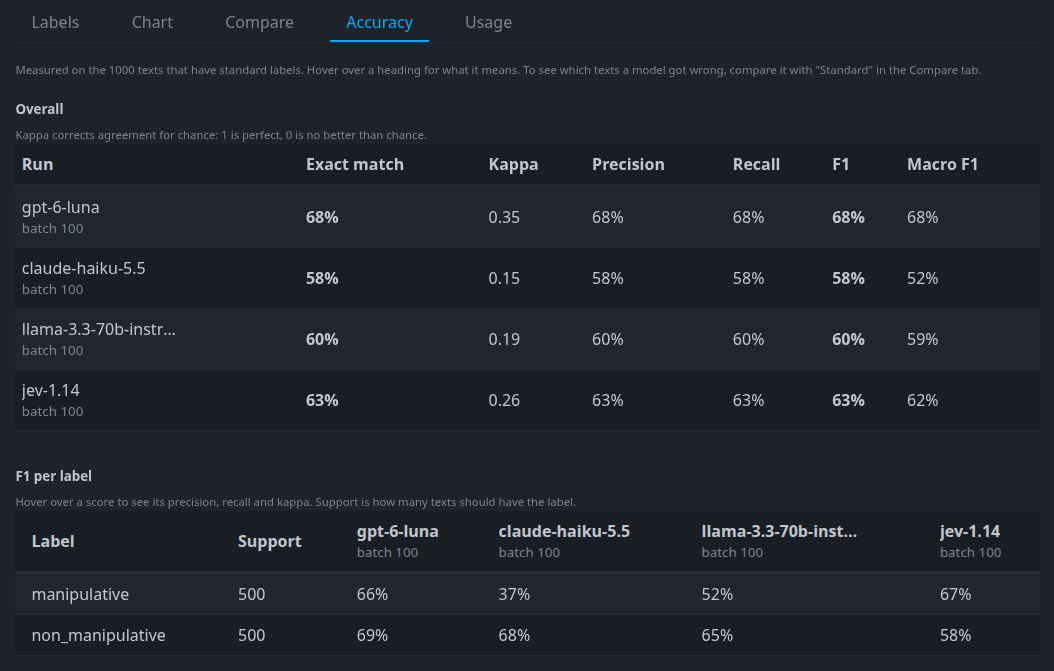}
    \caption{Accuracy statistics for model evaluation on MentalManip dataset.}
    \label{fig:appendix-mentalmanip-accuracy}
\end{figure}

\begin{figure}[H]
    \centering
    \includegraphics[width=\columnwidth]{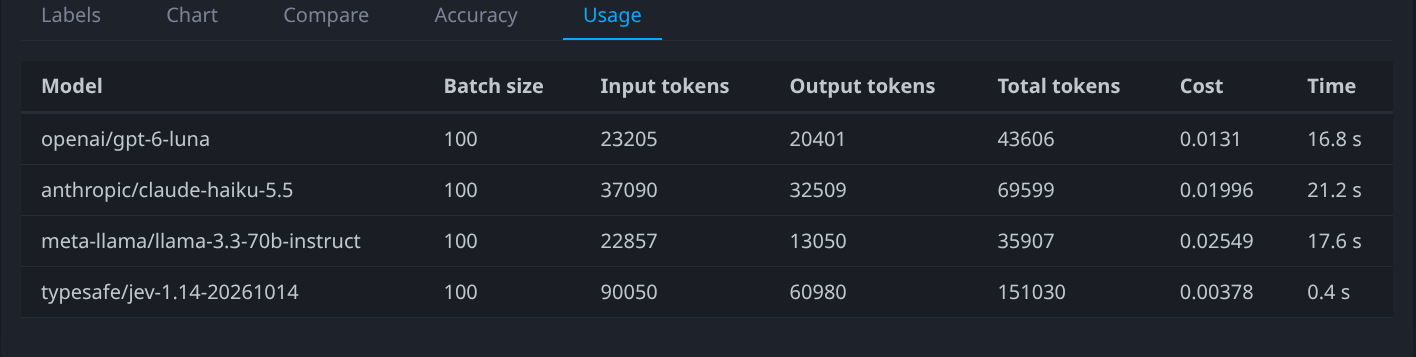}
    \caption{Usage statistics for model evaluation on TREC-QC dataset.}
    \label{fig:appendix-trecqc-usage}
\end{figure}

Figure~\ref{fig:appendix-mentalmanip-accuracy} shows the accuracy statistics for model evaluation on MentalManip dataset described in Section~\ref{sec:batch-evaluation} as seen in the user interface. Figure~\ref{fig:appendix-trecqc-usage} shows usage statistics on TREC-QC dataset.

\begin{figure}[H]
    \centering
    \includegraphics[width=\columnwidth]{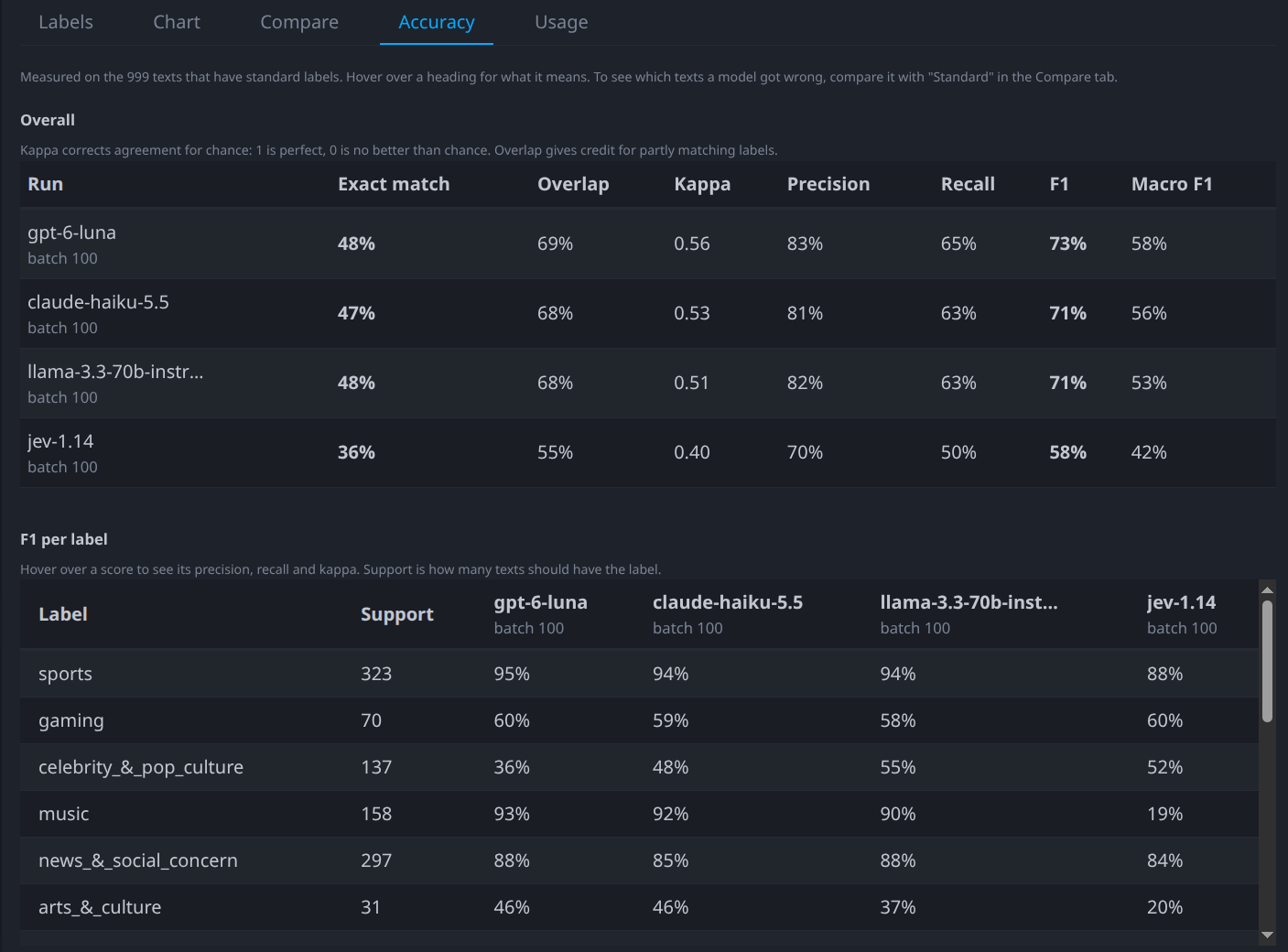}
    \caption{Accuracy comparison between models for multi-label classification task on TweetTopic dataset.}
    \label{fig:appendix-multi-comparison-accuracy}
\end{figure}

Figure~\ref{fig:appendix-multi-comparison-accuracy} shows the accuracy statistics including exact matches and overlap for comparison between several models for multi-label classification on the TweetTopic dataset described in Section~\ref{sec:model-evaluation}.

\begin{figure}[H]
    \centering
    \includegraphics[width=\columnwidth]{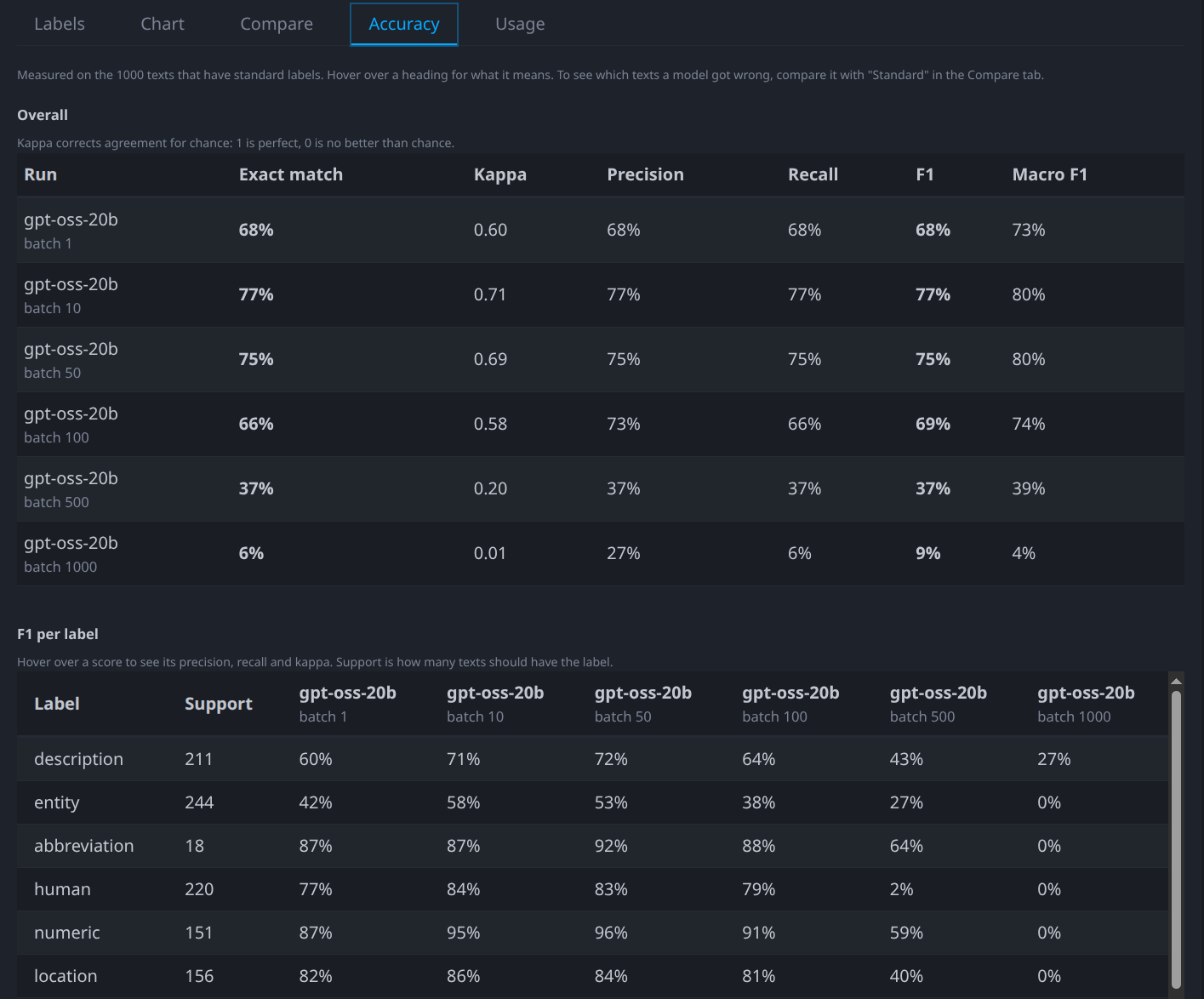}
    \caption{Accuracy statistics for different batch sizes for OpenAI GPT-OSS-20B.}
    \label{fig:appendix-batch-accuracy}
\end{figure}

\begin{figure}[H]
    \centering
    \includegraphics[width=\columnwidth]{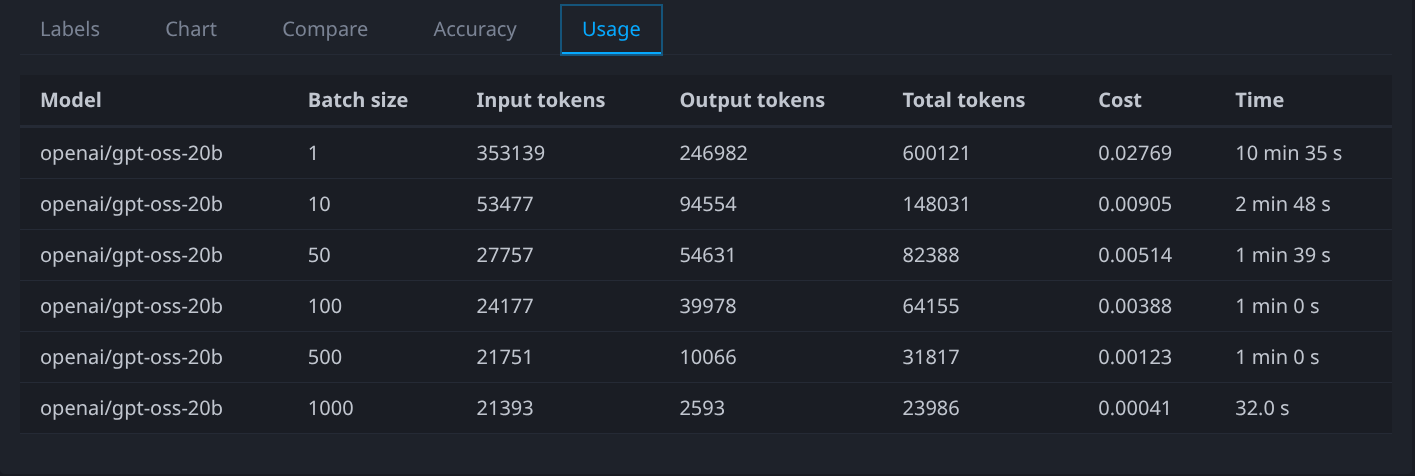}
    \caption{Usage statistics for different batch sizes for OpenAI GPT-OSS-20B.}
    \label{fig:appendix-batch-usage}
\end{figure}

Figure~\ref{fig:appendix-batch-accuracy} shows the accuracy statistics for the batch size evaluation for OpenAI GPT-OSS-20B described in Section~\ref{sec:batch-evaluation} as seen in the user interface. Figure~\ref{fig:appendix-batch-usage} shows usage statistics for the same case study.

\begin{figure}[H]
    \centering
    \includegraphics[width=\columnwidth]{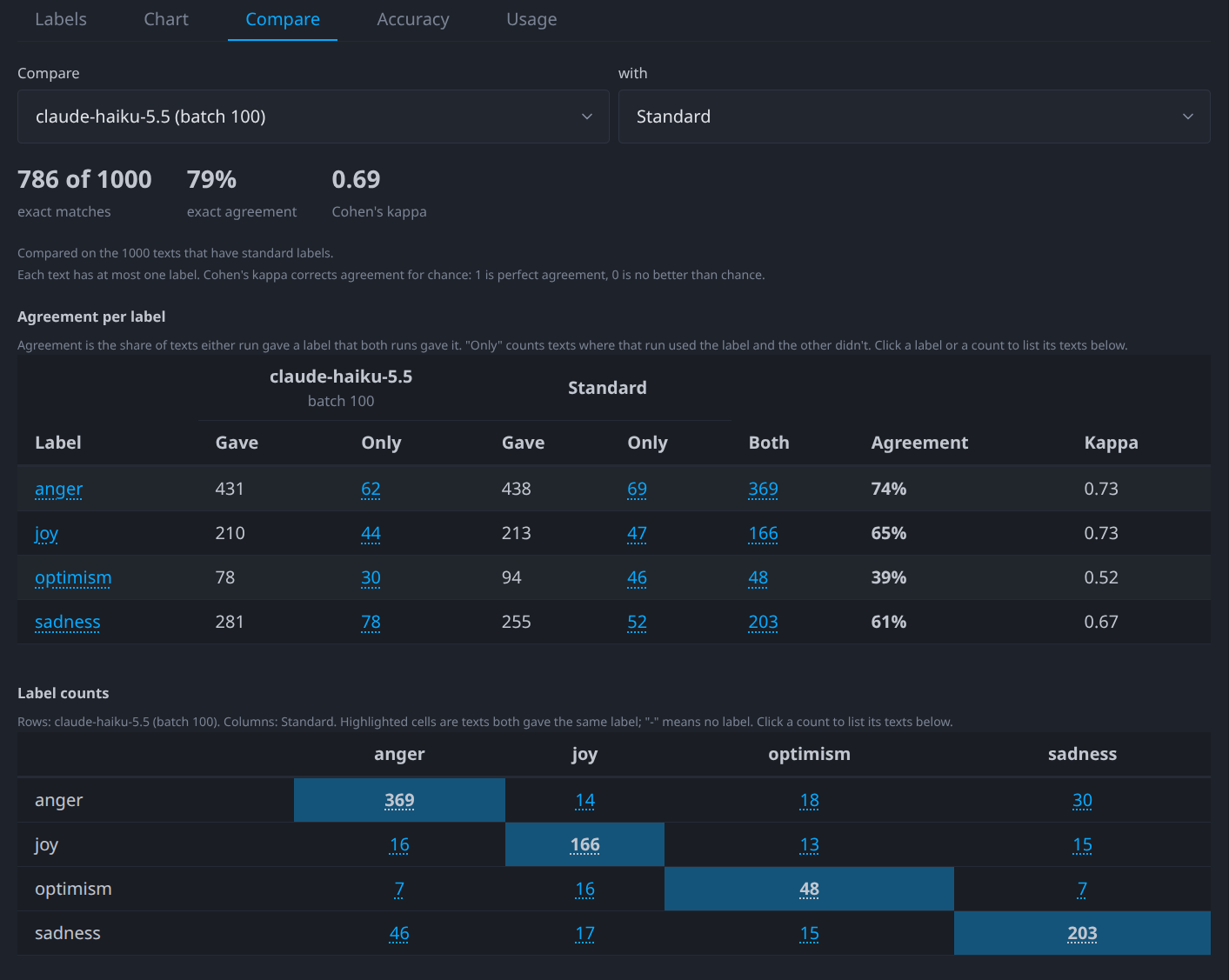}
    \caption{Comparison between Claude Haiku 5.5 and gold standard labels on SemEval dataset.}
    \label{fig:appendix-comparison-haiku5-standard}
\end{figure}

Figure~\ref{fig:appendix-comparison-haiku5-standard} shows the comparison between Claude Haiku 5.5 and gold standard labels described in Section~\ref{sec:family-comparison}.

\begin{figure}[H]
    \centering
    \includegraphics[width=\columnwidth]{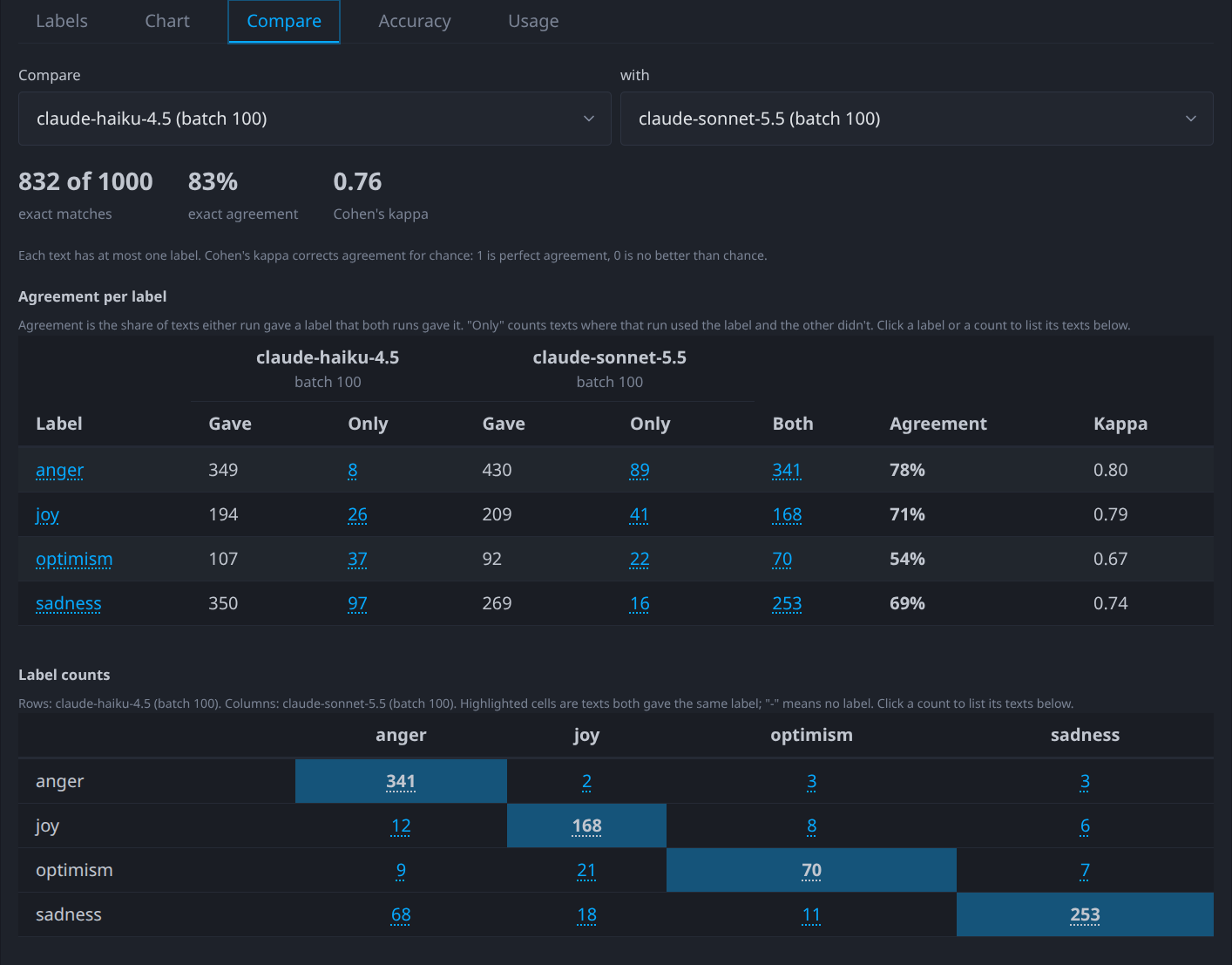}
    \caption{Comparison between Claude Haiku 4.5 and Claude Sonnet 5.5 on SemEval dataset.}
    \label{fig:appendix-comparison-haiku4-sonnet5}
\end{figure}

Figure~\ref{fig:appendix-comparison-haiku4-sonnet5} shows the comparison between Claude Haiku 4.5 and Claude Sonnet 5.5 labels described in Section~\ref{sec:family-comparison}.

\end{document}